\documentclass{article}
\usepackage{microtype}
\usepackage{graphicx}
\usepackage{booktabs}
\usepackage{array}
\usepackage{hyperref}

\usepackage[preprint]{icml2026}
\usepackage{amsmath,amssymb,mathtools,amsthm}
\usepackage[capitalize,noabbrev]{cleveref}
\usepackage{multirow}
\usepackage{xcolor}
\usepackage{colortbl}
\usepackage{float}
\definecolor{agentrow}{RGB}{228,243,228}

\theoremstyle{plain}

\theoremstyle{definition}

\icmltitlerunning{Agentic Data Curation}

\begin{document}

\twocolumn[{
  \icmltitle{Agentic Data Curation: \\ Coding Agents Can Train Policies to Privileged-Code Success Rates}
  \begin{icmlauthorlist}
    \icmlauthor{Yolanda X. Zhu}{ucb}
    \icmlauthor{Shuangyu Xie}{ucb}
    \icmlauthor{Kaiyuan Chen}{ucb}
    \icmlauthor{Uksang Yoo}{ucb}
    \icmlauthor{Yuke Zhu}{nv}
    \\
    \icmlauthor{Linxi ``Jim'' Fan}{nv}
    \icmlauthor{Spencer Huang}{nv}
    \icmlauthor{Ken Goldberg}{ucb}
  \end{icmlauthorlist}
  \icmlaffiliation{ucb}{UC Berkeley}
  \icmlaffiliation{nv}{NVIDIA}
  \icmlcorrespondingauthor{Yolanda X. Zhu}{xinyuezhu@berkeley.edu}
  \icmlkeywords{imitation learning, robot learning, coding agents, data engineering}
  \vskip 0.3in
\begin{minipage}{\textwidth}
\centering
\includegraphics[width=\textwidth]{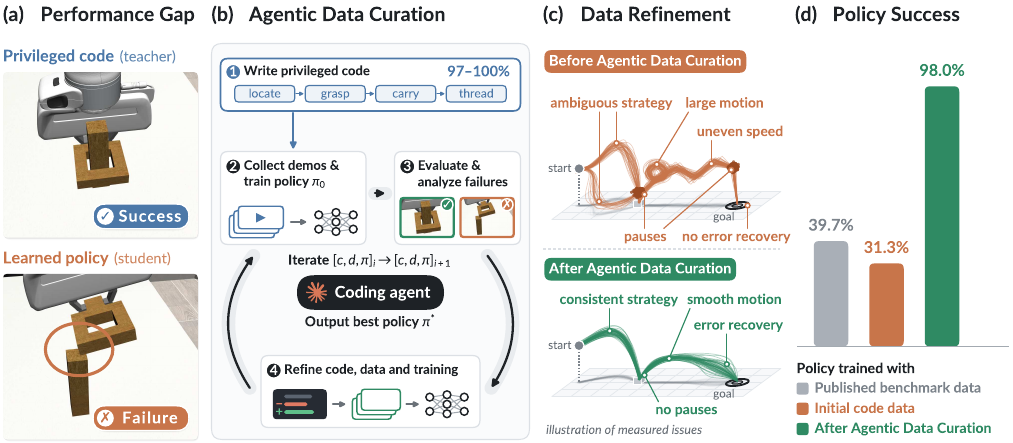}
\captionof{figure}{\textbf{Agentic Data Curation}, a novel, fully autonomous Agentic Robotics paradigm that
uses coding agents to iteratively write code that uses privileged information, such as ground-truth object poses, to train imitation learning policies. 
Agents iteratively curate demonstrations, train policies, evaluate and analyze failures, refine the code to curate specific demonstrations and adapt the training recipe to them, improving policy success. Each iteration $i$ yields a code version $c_i$, its data $d_i$ and a policy $\pi_i$. 
This paradigm addresses the \emph{teacher--student performance gap} between privileged code and the policies trained on its data. Policies trained with Agentic Data Curation significantly outperform those trained with published benchmarks. 
}

\label{fig:teaser}
\end{minipage}
\vskip 0.22in
}]
\printAffiliationsAndNotice{}

\begin{abstract}
Many imitation learning robot policies are trained in simulation on demonstrations from a teacher, privileged code that reads ground-truth object states and contacts.
However, these policies can perform poorly and substantially underperform the privileged code that generated their data. 
We call the gap between the success of privileged code and that of the policies trained on its data the \emph{teacher--student performance gap}. To address this gap, we introduce \emph{Agentic Data Curation}, a novel, fully autonomous Agentic Robotics paradigm that uses coding agents to iteratively write code that generates demonstrations, trains policies, evaluates and analyzes their failures and refines the code, the data and the training recipe to maximize policy success. 
The agents autonomously discover and fix subtle data flaws such as long pauses, ambiguous strategies and error-prone motions. Across 25 tasks on nine benchmarks, with policies from state-based BC-RNN to the vision-language-action models SmolVLA and $\pi_{0.5}$, average robot policy success on the eleven single tasks reaches 98.0\% with Agentic Data Curation, compared with 39.7\% with the benchmarks' published data and training recipes on the nine tasks that provide them, and some policies trained in simulation can transfer to real robots zero-shot. All code, data and policy checkpoints are open-sourced at \url{https://yolandaxzhu.com/agentic-data-curation/}.
\end{abstract}

\section{Introduction}
\label{sec:intro}





Many imitation learning robot policies are trained in simulation with a teacher--student approach~\cite{chen2019lbc}, in which a student policy imitates a teacher that has access to privileged information. The teacher is often privileged code, a program that reads ground-truth object states and contacts, and the student is a policy that sees only sensor inputs such as camera images. Using Agentic Robotics~\cite{chen2026gap}, such code can be written easily and quickly, succeed reliably and generate millions of demonstrations without human teleoperation.

However, the success of the student policy depends heavily on the quality of the demonstrations the teacher generates. Student policies can perform poorly and substantially underperform the privileged code that generated their data. We call the difference between the success of privileged code and that of the policies trained on its demonstrations the \emph{teacher--student performance gap}. It often persists with longer training or more demonstrations. 

The gap arises because the student is trained only on the teacher's observation--action pairs, which may not contain everything needed to reproduce the teacher's behavior.
The teacher may rely on information unavailable to the student (\emph{observability}), switch between strategies under similar observations (\emph{consistency}), or execute precise motions that amplify small policy errors (\emph{robustness}). None of these issues lowers the teacher's success, so they stay hidden until the student fails.

Addressing the gap has traditionally relied on manual work by a human robot learning engineer, who watches policy rollouts, forms a hypothesis about the cause of failure, modifies the data collection, retrains the policy and evaluates it again. Each round requires inspecting dozens of rollouts, manually curating the data and retraining the policy, and a single task often takes many rounds over several days or weeks, making the process slow and labor-intensive. 

We introduce \emph{Agentic Data Curation}, a novel, fully autonomous Agentic Robotics paradigm that uses coding agents to iteratively write privileged code that generates demonstrations, train policies, evaluate and analyze their failures and refine the code and data to maximize policy success (\cref{fig:teaser}). The coding agent acts as a robot learning engineer throughout, from writing the initial privileged code, the teacher, to delivering a successful student policy, with no human intervention. The agent writes the teacher as a graph-as-policy (GaP) program~\cite{chen2026gap}, Python code organized as a graph whose nodes are perception and motion modules. It then refines the code and the data, adapting the training recipe to the new data, while the training algorithm stays fixed. Along the way, the agent discovers and fixes data flaws such as long pauses, ambiguous strategies across demonstrations and error-prone motions.

Across 25 tasks on nine benchmarks, from state-based behavioral cloning to vision-language-action models, policies trained with Agentic Data Curation significantly outperform those trained with the published benchmarks' data and training recipes, reaching 98.0\% average policy success over the eleven single tasks, compared with 39.7\% with benchmark data on the nine tasks that provide them. When trained in an accurate simulation digital twin of a real task, some policies can transfer reliably to a real robot.

This paper makes three contributions.
\begin{list}{\arabic{enumi}.}{\usecounter{enumi}\setlength\topsep{6pt}\setlength\partopsep{0pt}\setlength\itemsep{3pt}\setlength\parsep{0pt}\setlength\leftmargin{1.6em}\setlength\labelwidth{1.2em}}
    \item Experiments on standard benchmarks that quantify the \emph{teacher--student performance gap}, showing that a teacher using privileged code with high success on some tasks generates initial data that trains policies whose success rates are over 50 percentage points lower than the teacher's.
    \item \emph{Agentic Data Curation}, a novel, fully autonomous Agentic Robotics paradigm in which a coding agent iteratively refines teacher versions, the data collection and the training recipe to maximize student policy success.
    \item Experiments showing that student policies trained with Agentic Data Curation significantly outperform those trained with the published benchmarks' data and training recipes, reaching 98.0\% average success on 11 single tasks, compared with 39.7\% with benchmark data on the nine tasks that provide them, and raising average success from 63.5\% to 94.7\% on the 15 tasks of two multi-task VLA suites. Two policies trained with Agentic Data Curation in simulation digital twins of real tasks transfer zero-shot to a real robot.
\end{list}

\section{Background}
\label{sec:background}

\subsection{Robot Policies Trained by Privileged Code}
\label{sec:privileged}

Many simulation benchmarks, such as robomimic, MimicGen, RoboTwin, RoboCasa, ManiSkill and LIBERO, provide demonstrations, and privileged code can generate them for every task~\cite{mandlekar2021matters,mandlekar2023mimicgen,jiang2025dexmimicgen,mu2025robotwin,chen2025robotwin2,nasiriany2024robocasa,tao2025maniskill3,liu2023libero}. Such code is popular because it needs no human teleoperation, succeeds reliably and scales to millions of demonstrations, and recent results suggest that language models can write it easily and quickly~\cite{ha2023scalingup,wang2024gensim}. The policy is then trained with noisy simulated sensor inputs, such as camera images, without the privileged information the code relies on. Policies trained this way have been shown to transfer to real robots without any real demonstrations~\cite{dalal2025manipgen,deng2025graspvla,deshpande2026molmobot}. 

\subsection{The Teacher--Student Performance Gap}
\label{sec:gap}

\setcounter{figure}{1}
\begin{figure}[t]
\centering
\includegraphics[width=\columnwidth]{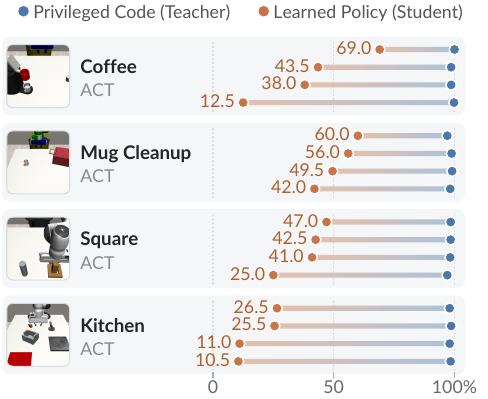}
\caption{\textbf{The Teacher--Student Performance Gap.} For each of four tasks, four different coding agents each wrote privileged code (blue), and all four programs succeed on at least 97\% of scenes, yet the success rates of policies trained on 1,000 demonstrations from each (orange) differ widely. Success (\%) on 200 held-out scenes.}
\label{fig:gap}
\end{figure}

Privileged code can solve a task very robustly, yet a model-free policy trained on these demonstrations and non-privileged sensor inputs is often substantially less successful. We define the \emph{teacher--student performance gap} as the difference in success between the privileged code (teacher) and the policies trained on its demonstrations (students). We measure this gap on four MimicGen tasks. As shown in \Cref{fig:gap}, for each task, four different coding agents each wrote privileged code that succeeds on at least 97\% of scenes, and we trained the same ACT policy on 1,000 demonstrations from each program with identical training procedures. The resulting policies reach only 10--69\% success, and the most successful teacher does not yield the best student.


\subsection{Addressing the Teacher--Student Performance Gap}
\label{sec:why-agents}

We recognize that the performance gap arises from the data rather than from the policy architecture or training algorithm, because the training data are the only difference between these policies. We attribute the gap to three data properties, (1) \emph{observability}. Privileged code acts on information the policy cannot see, such as exact object poses or internal timers. (2) \emph{consistency}~\cite{florence2021ibc,shafiullah2022bet}. Code that switches between strategies under the same observations generates data with an ambiguous strategy, which confuses the policy. (3) \emph{robustness}~\cite{ross2010efficient,simchowitz2025pitfalls}. Code that moves precisely, with no tolerance for small errors, never shows the policy how to recover when policy errors take it out of distribution. 

The recent success of coding agents leads us to hypothesize that coding agents could address the \emph{teacher--student performance gap}.
Coding agents resolve real software issues checked by tests and solve machine learning engineering tasks checked by a benchmark score~\cite{yang2024sweagent,huang2024mlagentbench,chan2025mlebench,jiang2025aide,lu2024aiscientist}. Frontier coding agents are very good at systematic reasoning. They \emph{measure} the current system, form a \emph{hypothesis} about what limits it, \emph{intervene} with a targeted change and \emph{check} the change against the verifier, and they repeat this iterative \emph{reasoning procedure} many times until performance reaches a plateau. 
Traditionally, robot learning engineers use a similar procedure by hand to improve a policy, but do not have the patience to iterate so many times. 
Coding agents can use the policy's success in simulation as an automatic verifier, and the data come from privileged code that the agent can edit directly. Furthermore, the agent can read the policy's observations and actions as data, which reveals details that are hard to quantify by observing raw videos.




\section{Agentic Data Curation}
\label{sec:agent}

We design and implement an Agentic Data Curation harness that runs the loop of \cref{fig:teaser}b. The agent first writes initial privileged code. It then repeatedly collects demonstrations and trains the student policy, evaluates the policy and analyzes its failures, and refines the code, the data and the training recipe. The policy trained on data from the initial code is $\pi_0$, and each pass through this loop, an \emph{iteration}, turns code, data and policy $[c,d,\pi]_i$ into $[c,d,\pi]_{i+1}$. All iterations for one experiment make up an \emph{improvement run}. The agent aims to maximize held-out success. Because differences above 98\% are mostly evaluation noise, the run ends when a submission reaches 98\%, when the budget runs out, or when the agent finds no further change that helps. The policy the agent submits for held-out evaluation is the final policy $\pi^*$.

Within this loop, the agent makes decisions as described in \cref{sec:why-agents}, and \cref{fig:loop} shows one full improvement run. Each improvement run uses one Claude Opus~5.5 agent in a sandboxed workspace containing the task description, the privileged code, the policy, the tools and a budget ledger. The agent chooses its own experiments, writes its own analysis scripts and edits the code itself. \Cref{tab:tools} lists the tools of each step and their budget cost. We provide a broad set of tools and let the agent choose among them.

\begin{table}[t]
\caption{\textbf{Agent Tools by Step.}}
\label{tab:tools}
\vskip 0.05in
\centering\small
\setlength{\tabcolsep}{3pt}
\begin{tabular}{@{}>{\raggedright}p{0.5in}>{\raggedright}p{0.98in}>{\raggedright}p{0.86in}l@{}}
\toprule
Step & Tool & What it does & Budget \tabularnewline
\midrule
Write code & Code check & Runs the privileged code on development scenes & free \tabularnewline
\midrule
Collect and train & Data collection & Records demonstrations from the code & demos \tabularnewline
 & \hspace{0.5em}noise injection & Adds noise to executed actions & \tabularnewline
 & \hspace{0.5em}state disturbances & Pushes the robot or an object during a chosen node & \tabularnewline
 & Training & Trains the policy on a chosen data mix and length & steps \tabularnewline
\midrule
Evaluate and analyze & Evaluation & Evaluates a checkpoint on development scenes & free \tabularnewline
 & Rollout videos & Shows policy rollouts & free \tabularnewline
 & Node-aligned failure analysis & Finds where failed rollouts deviate from the code & free \tabularnewline
 & Repair guides & Common failures and fixes & free \tabularnewline
 & Evaluation submission & Scores a policy on held-out scenes & \begin{tabular}[t]{@{}l@{}}3 total\\(5 for VLAs)\end{tabular} \tabularnewline
\midrule
Refine & Code editing & Edits the code and the training recipe & free \tabularnewline
\bottomrule
\end{tabular}
\vskip -0.1in
\end{table}

\subsection{Writing the Privileged Code (Teacher)}
\label{sec:gap-expert}

For every task, a coding agent writes the initial code using the graph-as-policy (GaP) agentic robotics harness~\cite{chen2026gap}, Python code organized as a graph whose nodes are perception and motion modules, such as locating the object, descending to it, closing the gripper and checking the grasp. The agent can use camera images and privileged simulator state to write the program, and it revises the code until it solves the task on at least 98\% of 200 development scenes.

\setcounter{figure}{2}
\begin{figure*}[t]
\centering
\includegraphics[width=\textwidth]{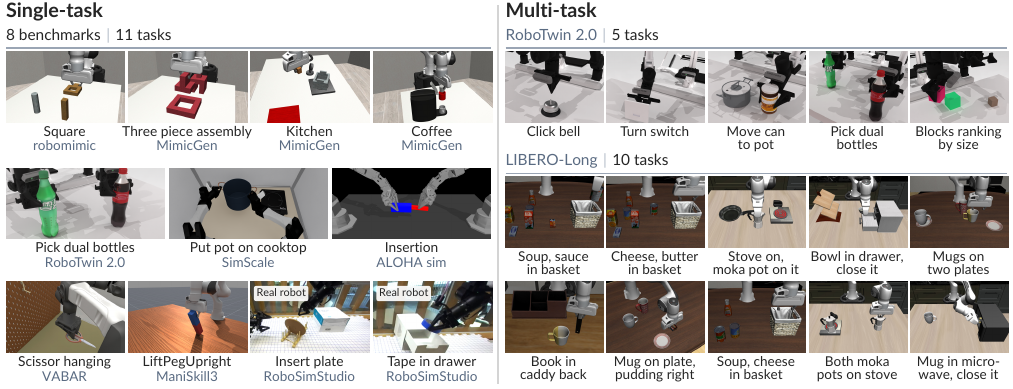}
\caption{\textbf{25 Tasks on Nine Benchmarks.} Eleven single tasks, including two simulation digital twins of real tasks, and the five \emph{RoboTwin 2.0} tasks and ten \emph{LIBERO-Long} tasks of the multi-task suites.}
\label{fig:gallery}
\end{figure*}

\begin{table*}[t]
\caption{\textbf{Main Results.} Success (\%) on 200 held-out scenes per single task and 50 per task for the multi-task suites (per-task results in \cref{tab:main-multi}). Privileged code is the success of the initial privileged code on 500 held-out scenes. Benchmark data are the published demonstrations, trained with the official recipe, and final code data come from the final code. Policy implementations are in parentheses. $\Delta$ is final code data minus benchmark data. The two twin tasks have no benchmark data, so their $\Delta$ is N/A, and the means of benchmark data and $\Delta$ are over the nine tasks with benchmark data.}
\label{tab:main-single}
\vskip 0.08in
\centering\small
\setlength{\tabcolsep}{3pt}\renewcommand{\arraystretch}{1.15}
\resizebox{\textwidth}{!}{\begin{tabular}{@{}lllrrrrr@{}}
\toprule
& & & & \multicolumn{3}{c}{Student policy trained on} & \\
\cmidrule(lr){5-7}
Policy architecture & Benchmark & Task & \multicolumn{1}{c}{Privileged code (teacher)} & benchmark data & initial code data & final code data & $\Delta$ \\
\midrule
BC-RNN (robomimic) & robomimic & Square & 100.0 & 69.0 & 0.0 & \textbf{100.0} & +31.0 \\
BC-Transformer (robomimic) & MimicGen & Three Piece Assembly & 97.0 & 11.5 & 15.5 & \textbf{97.0} & +85.5 \\
\midrule
Diffusion Policy (RoboTwin) & RoboTwin 2.0 & Pick Dual Bottles & 99.2 & 41.5 & 85.5 & \textbf{100.0} & +58.5 \\
Diffusion Policy (LeRobot) & MimicGen & Kitchen & 98.2 & 61.0 & 33.5 & \textbf{98.0} & +37.0 \\
Diffusion Policy (LeRobot) & SimScale & Put Pot on Cooktop & 100.0 & 42.0 & 2.5 & \textbf{97.5} & +55.5 \\
\midrule
ACT (official) & ALOHA sim & Insertion & 100.0 & 22.5 & 37.0 & \textbf{99.5} & +77.0 \\
ACT (LeRobot) & MimicGen & Coffee & 98.6 & 45.0 & 42.5 & \textbf{98.5} & +53.5 \\
ACT (LeRobot) & VABAR & Scissor Hanging & 100.0 & 13.5 & 8.5 & \textbf{97.0} & +83.5 \\
ACT (LeRobot) & ManiSkill3 & LiftPegUpright & 99.4 & 51.5 & 97.0 & \textbf{98.0} & +46.5 \\
\midrule
\multicolumn{8}{@{}l}{\textit{Simulation digital twins of real tasks}} \\
ACT (LeRobot) & RoboSimStudio & Insert Plate & 99.4 & N/A & 16.0 & \textbf{95.0} & N/A \\
ACT (LeRobot) & RoboSimStudio & Tape in Drawer & 98.2 & N/A & 6.5 & \textbf{97.5} & N/A \\
\midrule
\multicolumn{8}{@{}l}{\textit{Multi-task }} \\
SmolVLA (LeRobot) & LIBERO-Long & 10 tasks (mean) & 99.6 & 71.4 & 33.4 & \textbf{93.6} & +22.2 \\
$\pi_{0.5}$ (openpi) & RoboTwin 2.0 & 5 tasks (mean) & 99.5 & 47.6 & 82.8 & \textbf{96.8} & +49.2 \\
\midrule
\multicolumn{3}{@{}l}{Single-task mean} & 99.1 & 39.7 & 31.3 & \textbf{98.0} & +58.7 \\
\bottomrule
\end{tabular}}
\vskip -0.1in
\end{table*}

\begin{table}[t]
\caption{\textbf{Multi-Task Results per Task.} Held-out evaluation success (\%) of one policy per suite, 50 held-out scenes per task: SmolVLA on the ten \emph{LIBERO-Long} tasks and $\pi_{0.5}$ on five \emph{RoboTwin 2.0} tasks. Columns as in \cref{tab:main-single}.}
\label{tab:main-multi}
\vskip 0.08in
\centering\footnotesize
\setlength{\tabcolsep}{3pt}\renewcommand{\arraystretch}{1.15}
\resizebox{\columnwidth}{!}{\begin{tabular}{@{}lrrrrr@{}}
\toprule
& & \multicolumn{3}{c}{Student policy trained on} & \\
\cmidrule(lr){3-5}
Task & \begin{tabular}[b]{@{}c@{}}Privileged\\code (teacher)\end{tabular} & \begin{tabular}[b]{@{}c@{}}benchmark\\data\end{tabular} & \begin{tabular}[b]{@{}c@{}}initial\\code data\end{tabular} & \begin{tabular}[b]{@{}c@{}}final\\code data\end{tabular} & $\Delta$ \\
\midrule
\multicolumn{6}{@{}l}{\textit{SmolVLA, \emph{LIBERO-Long} (single arm)}} \\
Soup and Sauce in Basket & 100.0 & 62.0 & 14.0 & \textbf{92.0} & +30.0 \\
Cheese and Butter in Basket & 98.4 & 78.0 & 62.0 & \textbf{84.0} & +6.0 \\
Moka Pot on Stove & 100.0 & 80.0 & 52.0 & \textbf{94.0} & +14.0 \\
Bowl in Drawer & 99.6 & 92.0 & 60.0 & \textbf{96.0} & +4.0 \\
Two Mugs on Plates & 100.0 & 72.0 & 42.0 & \textbf{98.0} & +26.0 \\
Book in Caddy & 100.0 & 92.0 & 36.0 & \textbf{100.0} & +8.0 \\
Mug on Plate, Pudding & 98.4 & 42.0 & 28.0 & \textbf{98.0} & +56.0 \\
Soup and Cheese in Basket & 99.8 & 66.0 & 14.0 & \textbf{90.0} & +24.0 \\
Both Moka Pots on Stove & 100.0 & 54.0 & 0.0 & \textbf{94.0} & +40.0 \\
Mug in Microwave & 99.4 & 76.0 & 26.0 & \textbf{90.0} & +14.0 \\
\midrule
Mean & 99.6 & 71.4 & 33.4 & \textbf{93.6} & +22.2 \\
\midrule
\multicolumn{6}{@{}l}{\textit{$\pi_{0.5}$, \emph{RoboTwin 2.0} (bimanual)}} \\
Click Bell & 100.0 & 48.0 & 100.0 & \textbf{100.0} & +52.0 \\
Turn Switch & 98.6 & 50.0 & 22.0 & \textbf{92.0} & +42.0 \\
Move Can to Pot & 100.0 & 66.0 & 100.0 & \textbf{100.0} & +34.0 \\
Pick Dual Bottles & 99.2 & 60.0 & 96.0 & \textbf{100.0} & +40.0 \\
Blocks Ranking by Size & 99.6 & 14.0 & 96.0 & \textbf{92.0} & +78.0 \\
\midrule
Mean & 99.5 & 47.6 & 82.8 & \textbf{96.8} & +49.2 \\
\bottomrule
\end{tabular}}
\vskip -0.1in
\end{table}

\subsection{Collecting Demonstrations and Training Policies}
\label{sec:collect-train}

The first data collection uses the initial code with a standard number of demonstrations, keeping only successful episodes, and trains the policy with a standard recipe (\cref{tab:app-settings}). The policy trained on these \emph{initial code data} is $\pi_0$, reported in the initial ($\pi_0$) column of \cref{tab:main-single}, and starts the improvement loop. In later iterations, the agent collects new data with its refined code and collection settings, and retrains the policy on the data mix it chooses.

\paragraph{Perturbation injection.}
Noise-free demonstrations cover only the states visited during the code's normal execution, but policies make small errors and reach states not covered by the data.
Perturbations expand the states covered by the demonstrations in two ways. With \emph{noise injection}, following DART~\cite{laskey2017dart}, noise is added to the code's actions, while the code's intended actions are recorded as correction labels, so the demonstrations show how the code corrects small errors. With \emph{state disturbances}, the tool pushes the robot or an object during a chosen node, and the demonstrations show how to recover. The agent decides which perturbations to apply, when and at what magnitude, how many demonstrations to collect with each, and how to combine clean and perturbed collections.

\subsection{Evaluating and Analyzing Failures}
\label{sec:evaluate}
\label{sec:feedback}

The agent evaluates checkpoints on development scenes, which are disjoint from the held-out scenes, watches rollouts, runs node-aligned failure analysis and writes its own analyses. It can submit a checkpoint for held-out evaluation at most three times per improvement run (five for the multi-task VLA suites), and receives only its success rate.

\paragraph{Node-aligned failure analysis.}
Agents often debug by locating where a failure happens, so we provide a systematic tool for this.
Because the code is a graph of nodes (\cref{sec:gap-expert}), a failed policy rollout can be compared with those demonstrations node by node.
The tool aligns each failed rollout with the code's demonstrations, breaks it into the code's nodes, and reports measured facts, namely the number of failed rollouts that first deviate at each node, how failed rollouts end, and, at grasp, release and contact moments, how far the policy's states spread relative to the code's tolerance. It also flags likely data flaws in the demonstrations (long pauses, ambiguous strategies within a node, arm contacts and large wrist turns), and reports how often policies fail where each occurs (\cref{fig:feedback}a).
Agents often ran this analysis to locate errors before deciding what to change.

\setcounter{figure}{3}
\begin{figure}[t]
\centering
\includegraphics[width=\linewidth]{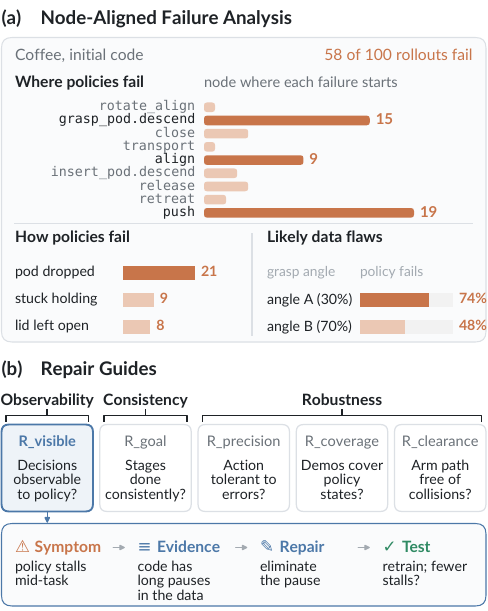}
\caption{\textbf{Node-Aligned Failure Analysis and Repair Guides.} (a) Failure analysis of the initial \emph{MimicGen Coffee} policy, showing where failed rollouts first diverge from the code's demonstrations, how they fail, and likely data flaws in the demonstrations (two grasp angles). (b) The five repair guides, each a known cause of imitation learning failure.}
\label{fig:feedback}
\end{figure}

\paragraph{Repair guides.}\label{sec:cards}
To help the agent form hypotheses for policy failures, we provide five repair guides, each describing a common reason why imitation learning policies fail, drawn from prior work~\cite{weihs2021advisor,ross2010efficient,florence2021ibc}. They are grouped by the three data properties of \cref{sec:gap}, observability, consistency and robustness (\cref{fig:feedback}b), and each gives a symptom, the evidence that supports it and a candidate repair method. Agents often consulted the guides and checked their hypotheses with their own analysis scripts.

\subsection{Refining Code, Data and Training}
\label{sec:improvement}
\label{sec:check}

Based on its analysis, the agent changes whatever it believes limits policy learning and returns to data collection and training. It edits the code directly and sets the data mix, the training length, the checkpoint and the actions executed per chunk as arguments of the collection, training and evaluation tools. Every data collection, training run and submission is charged to the budget (Appendix~\ref{app:budget}).

\section{Experiments and Results}
\label{sec:results}

We ask four questions. (Q1) Can coding agents address the \emph{teacher--student performance gap} for diverse benchmarks, robots and policy types? (Q2) Does this extend to multi-task vision-language-action policies? (Q3) Can Agentic Data Curation transfer to the real world? (Q4) What approaches work well for Agentic Data Curation? \Cref{sec:discoveries} answers Q4. 

\subsection{Experimental Setup}

\paragraph{Benchmarks.}
We choose open-access tasks that differ in simulator, benchmark, robot, task, observation input and policy type. This yields thirteen experiments (25 distinct tasks) on nine benchmarks (robomimic, MimicGen, ALOHA, RoboTwin 2.0, SimScale, VABAR, RoboSimStudio, ManiSkill3 and LIBERO~\cite{mandlekar2021matters,mandlekar2023mimicgen,zhao2023act,chen2025robotwin2,yamlab,xie2026vabar,chen2026robosimstudio,tao2025maniskill3,liu2023libero}), with policies ranging from state-based BC-RNN and BC-Transformer to image-based Diffusion Policy and ACT and the vision-language-action models SmolVLA and $\pi_{0.5}$~\cite{mandlekar2021matters,chi2023diffusion,zhao2023act,shukor2025smolvla,black2025pi05}. Each policy is trained and evaluated within its task's scene distribution. In the two multi-task suites, one policy performs all tasks of the suite, a separate agent writes each task's initial code, and a single agent then improves the code of every task (\cref{app:loop}).

\paragraph{Three policies and evaluation protocol.}
Each row compares three policies that differ only in their training data and recipe. Published benchmark data serve as an external reference, initial code data give the agent's starting point $\pi_0$, and the improvement from $\pi_0$ to $\pi^*$ measures how much of the gap the agent closes.
\emph{Published benchmark data} ($d_B$) are the demonstrations provided by the benchmark, and we train on them with its official recipe.
\emph{Initial code data} ($d_0$) are demonstrations from the initial privileged code. \emph{Final code data} ($d_N$) are collected with the final code after $N$ iterations. The policy trained on them is $\pi^*$, the policy the agent submitted for held-out evaluation, and the tables label each policy by the data it is trained on. In the tables, $\Delta$ is the success of the policy trained on final code data minus that of the policy trained on benchmark data, or on initial code data for the real-world tasks, which have no benchmark data.
Single tasks are evaluated on 200 held-out scenes, and the multi-task suites on 50 held-out scenes per task.

\subsection{Quantitative Results}

\paragraph{Q1: Can coding agents address the \emph{teacher--student performance gap}?}
Yes. Starting from initial teacher data, the agents raise average policy success over the eleven single tasks from 31.3\% to 98.0\%, nearly matching the privileged code (99.1\%) (\cref{tab:main-single}). The resulting student policies also significantly outperform those trained with the published benchmarks' data and training recipes (39.7\% on average), improving each of the nine tasks with benchmark data by at least 31 points and six of them by more than 50 points. \textbf{These results indicate that much of what limits student policies lies in their data and training recipes rather than in the policy itself, and that Agentic Data Curation can automatically discover data and training recipes that lead to substantially better policies.}

\paragraph{Q2: Does this improvement extend to multi-task VLAs?}
Yes, in both multi-task suites. On \emph{LIBERO-Long}, demonstrations from near-perfect privileged code for ten tasks train a SmolVLA policy that succeeds on only 33.4\% of scenes. The agent tracked success per task, fixed the code of the weakest tasks, collected more demonstrations for them and executed 25 instead of 1 action per chunk, raising the policy to 93.6\% and improving all ten tasks (\cref{tab:main-multi}). On five bimanual \emph{RoboTwin 2.0} tasks, the agent likewise fixed the tasks in order of weakness and collected the most data for the hardest one, \emph{Turn Switch}, which rose from 22.0\% to 92.0\%. A single fully fine-tuned $\pi_{0.5}$ policy then reaches 96.8\% across the five tasks. \textbf{Beyond fixing the code of each task, the agent balances data across tasks to maximize the success of multi-task vision-language-action policies.}

\paragraph{Q3: Can Agentic Data Curation transfer to the real world?}
We also ran Agentic Data Curation on two real bimanual tasks, \emph{Insert Plate} and \emph{Tape in Drawer}, through a real-to-sim-to-real pipeline. We first built a simulation digital twin of each task. To make the policies robust to the sim-to-real gap, we extensively randomize appearance (RGB textures and colors), lighting, object poses and object geometry, and the agent optimizes policy success under this randomization. The policies $\pi^*$, trained only in simulation, transfer to the real robot zero-shot and succeed in 20 of 20 real trials on \emph{Insert Plate} and 19 of 20 on \emph{Tape in Drawer}, close to their success in simulation (\cref{tab:real}). The only failure came from a small physics mismatch between simulation and the real robot, where the tape slid deeper into the gripper than in simulation and took the policy out of distribution. This suggests a promising path for coding agents to autonomously train robust policies that work in the real world without human intervention.

\begin{table}[t]
\caption{\textbf{Real-World Results.} Success (\%) in the simulation digital twin (200 held-out scenes) and on the real robot (20 trials), with no real demonstrations or fine-tuning. Images are frames of the real-robot rollouts. Columns as in \cref{tab:main-single}.}
\label{tab:real}
\vskip 0.05in
\centering\small
\setlength{\tabcolsep}{3pt}\renewcommand{\arraystretch}{1.15}
\resizebox{\columnwidth}{!}{\begin{tabular}{@{}lcccc@{}}
\toprule
 & \multicolumn{3}{c}{Simulation} & Real robot \\
\cmidrule(lr){2-4}\cmidrule(lr){5-5}
 & & \multicolumn{2}{c}{Student policy trained on} & Student policy \\
\cmidrule(lr){3-4}\cmidrule(lr){5-5}
Task & \begin{tabular}[b]{@{}c@{}}Privileged\\code (teacher)\end{tabular} & \begin{tabular}[b]{@{}c@{}}initial\\code data\end{tabular} & \begin{tabular}[b]{@{}c@{}}final\\code data\end{tabular} & \begin{tabular}[b]{@{}c@{}}final\\code data\end{tabular} \\
\midrule
\raisebox{-0.42\height}{\includegraphics[height=0.40in]{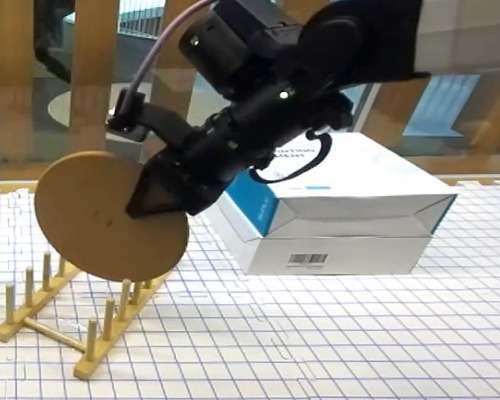}}\hspace{3pt}Insert Plate & 99.4 & 16.0 & 95.0 & \textbf{100.0} \\[1pt]
\raisebox{-0.42\height}{\includegraphics[height=0.40in]{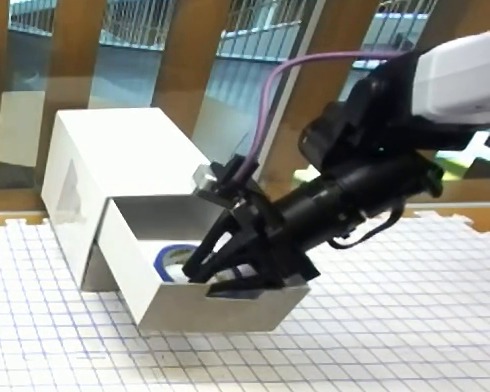}}\hspace{3pt}Tape in Drawer & 98.2 & 6.5 & 97.5 & \textbf{95.0} \\
\bottomrule
\end{tabular}}
\vskip -0.1in
\end{table}

\begin{figure}[t]
\centering
\includegraphics[width=\columnwidth]{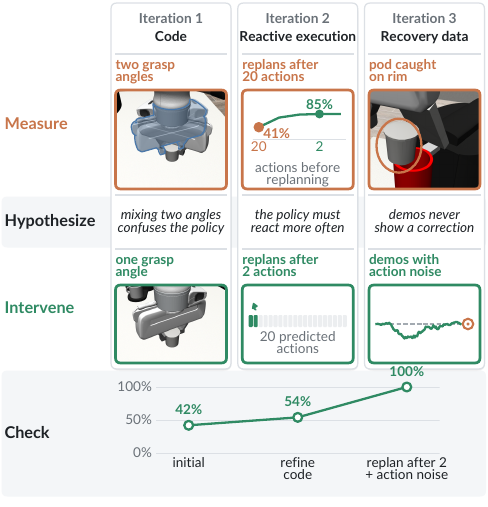}
\caption{\textbf{The Reasoning Procedure in One Improvement Run on \emph{MimicGen Coffee}.} Each iteration measures, hypothesizes, intervenes and checks. It rewrites the code to use one grasp angle, replans after 2 instead of 20 actions so the policy reacts faster, and collects demonstrations with action noise to add recovery behavior. The check row shows success on 100 development scenes, and held-out success rose from 42.5\% to 98.5\%.}
\label{fig:loop}
\end{figure}

\section{How Agentic Data Curation Addresses the Teacher--Student Gap}
\label{sec:discoveries}

\begin{figure*}[t]
\centering
\includegraphics[width=\textwidth]{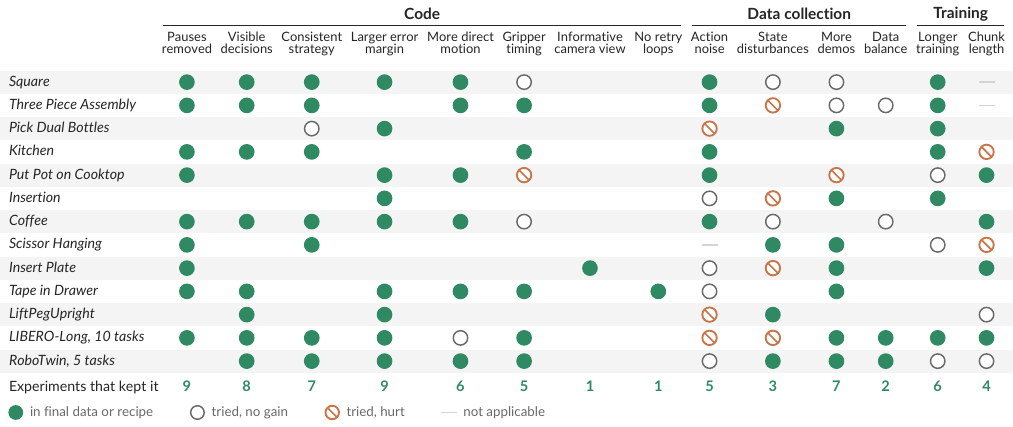}
\caption{\textbf{What the Agents Changed, Kept and Discarded.} Each row is an experiment and each column a change, grouped into changes to the code, the data collection and the training. Filled marks are in the final data or recipe, hollow marks were tried with no gain, and slashed marks were tried and hurt.}
\label{fig:changes}
\end{figure*}

We analyze the complete logs, analysis scripts and final reports of every improvement run. The agents' work follows the reasoning procedure of \cref{sec:why-agents}, and \cref{fig:loop} shows one improvement run in full. Below we describe what the agents did in each of these four steps.

\subsection{\emph{Measuring} Where Policies Fail}
\label{sec:diagnosis}

To find where policies fail, agents typically started from failure analysis, which tells them at which node policy rollouts fail. They then wrote their own targeted analysis code, reading the recorded rollouts directly and reusing the privileged code and the simulator. They mostly used four kinds of comparison.

\textbf{(1) Policy versus code.} Agents compared what the policy and the code do at the same node. On \emph{robomimic Square}, the agent found that policies closed the gripper well above the nut and missed the handle, where the code closed low.

\textbf{(2) Failed versus successful rollouts.} Agents looked for the quantity that separates failures from successes. On \emph{RoboTwin 2.0 Pick Dual Bottles}, the agent found that bottles slipped away only when the policy's gripper stopped slightly short, because the code grasped each bottle near its jaw tips and left no margin for error.

\textbf{(3) Demonstrations against each other.} Agents checked whether the code itself behaves consistently. On \emph{MimicGen Coffee}, the agent found that the code grasped the pod at one of two wrist angles, and that policies failed more often at the rarer one.

\textbf{(4) Replays and videos.} When numbers were not enough, agents replayed rollouts or analyzed their videos to reason about failures.

\subsection{\emph{Hypothesizing} Data Flaws}
\label{sec:mechanisms}

\begin{figure*}[t]
\centering
\includegraphics[width=\textwidth]{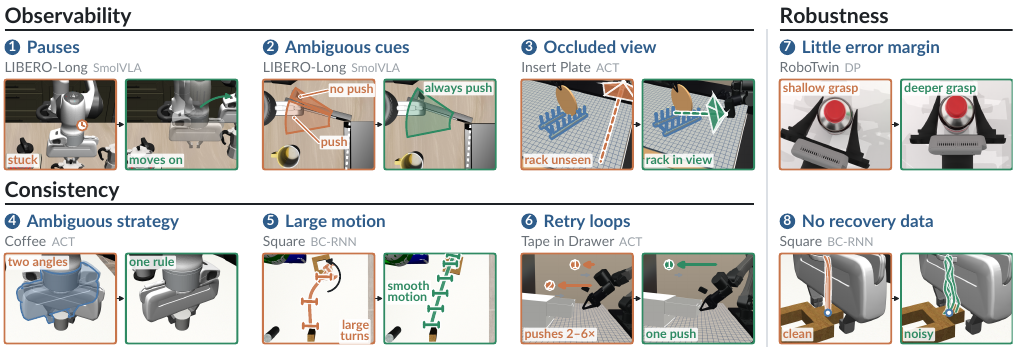}
\caption{\textbf{Data Flaws the Agents Found and Fixed.} \emph{Observability}, (1) pauses, (2) ambiguous cues and (3) an occluded view. \emph{Consistency}, (4) ambiguous strategy, (5) large motion and (6) retry loops. \emph{Robustness}, (7) little error margin and (8) no recovery data. Each example shows the flaw (orange) and the agent's fix (green).}
\label{fig:cases}
\end{figure*}

Agents mainly traced the causes of these failures to data flaws, each violating one of the three data properties of \cref{sec:why-agents}, namely observability, consistency and robustness. These properties match the three classic reasons why imitation learning fails, namely hidden information~\cite{weihs2021advisor}, multimodal actions~\cite{florence2021ibc} and covariate shift~\cite{ross2011dagger}, respectively, and are shown in \cref{fig:cases} and listed per experiment in \cref{fig:changes}.

\paragraph{Observability.}Code violates observability when it relies on cues the policy cannot perceive.

\emph{Pauses.} The most common case is a pause, in which the code waits although nothing visible changes, so the policy cannot tell when to move and either stalls or moves too early. On \emph{LIBERO-Long} (SmolVLA), such pauses made policies freeze in 42\% of runs. The agent removed them, which cut freezing to 2\%. Agents removed pauses in 9 of 13 experiments.

\emph{Ambiguous cues.} The code also makes decisions without a clear visual cue. On \emph{LIBERO-Long}, it pushed the microwave door further open only when the door's angle was below a threshold, but the door looks nearly the same just below and just above that angle. The agent removed this condition and made every demonstration push the door, so the policy no longer relies on a cue it cannot see.

\emph{Occluded view.} On \emph{RoboSimStudio Insert Plate}, the agent found that the right wrist camera could not see the insertion while the right arm inserted the plate. The agent then parked the left wrist camera beside the rack to watch the right arm insert the plate, which raised held-out success from 89.5\% to 95.0\% with the same 1,000 demonstrations.

\paragraph{Consistency.}Code may complete a task in several ways, but mixing them confuses the policy, since similar observations then lead to different actions~\cite{florence2021ibc,shafiullah2022bet}.

\emph{Ambiguous strategy.} On \emph{MimicGen Coffee}, the code grasped the pod at one of two wrist angles, in 30\% and 70\% of demonstrations, and policies failed more often at the rarer angle. The agent replaced the choice with one consistent grasp angle. On \emph{MimicGen Kitchen}, the code split between two bread-grasp headings (55\% and 45\%), and the agent fixed one heading so that every demonstration grasps the bread the same way.

\emph{Large motion.} On \emph{robomimic Square}, 63\% of the initial demonstrations turned the wrist largely before carrying the nut. The agent removed this in-place turn from the code, and none of the new demonstrations turn the wrist in place.

\emph{Retry loops.} On \emph{RoboSimStudio Tape in Drawer}, the code initially pushed the drawer 2 to 6 times to close it. The policy copied this loop and often got stuck pushing and backing off. The agent corrected the code, so it now closes the drawer in one push in most demonstrations.

\paragraph{Robustness.}Code-based teachers rarely make mistakes, so their demonstrations show little recovery, and small policy errors lead to states the policy never learned to handle~\cite{ross2010efficient,simchowitz2025pitfalls}.

\emph{Little error margin.} On \emph{RoboTwin 2.0 Pick Dual Bottles}, the code grasped each bottle near the gripper's fingertips, so bottles slipped whenever the policy stopped slightly short. On \emph{ALOHA Insertion}, the peg started close to the socket, leaving the policy little room to align it. The agent moved the grasp deeper on \emph{Pick Dual Bottles} (81\% to 90\%) and started the peg farther from the socket on \emph{ALOHA Insertion} (78\% to 93\%).

\emph{No recovery data.} On tasks with precise insertion or placement, such as \emph{MimicGen Three Piece Assembly}, policies often failed when parts were slightly misaligned, a state the clean demonstrations never show. As in DART~\cite{laskey2017dart} and in contrast to DAgger~\cite{ross2011dagger}, which needs an oracle to relabel the policy's own states, the agent added action noise during data collection, causing small errors that the code then corrected. These recovery examples raised success from 22\% to 95\% on \emph{Three Piece Assembly} and from 66\% to 96\% on \emph{robomimic Square}.

\subsection{\emph{Intervening} on the Code, the Data and the Training}
\label{sec:recipe}

\begin{table}[t]
\caption{\textbf{Final Recipes Chosen by the Agents.} Demonstrations and training updates relative to the official recipe, and executed chunk length where changed.}
\label{tab:recipes}
\vskip 0.05in
\centering\small
\setlength{\tabcolsep}{2.5pt}
\begin{tabular*}{\columnwidth}{@{\extracolsep{\fill}}lrrr@{}}
\toprule
Experiment & Demos & Train & Chunk \\
\midrule
robomimic Square & 1$\times$ & 2$\times$ & \\
MimicGen Three Piece Assembly & 1$\times$ & 5$\times$ & \\
RoboTwin 2.0 Pick Dual Bottles & 2$\times$ & 2$\times$ & \\
MimicGen Kitchen & 1$\times$ & 5$\times$ & \\
SimScale Put Pot & 1$\times$ & 1$\times$ & 8$\to$12 \\
ALOHA Insertion & 10$\times$ & 3$\times$ & \\
MimicGen Coffee & 1$\times$ & 0.5$\times$ & 20$\to$2 \\
VABAR Scissor Hanging & 5$\times$ & 1$\times$ & \\
RoboSimStudio Insert Plate & 5$\times$ & 0.5$\times$ & 20$\to$40 \\
RoboSimStudio Tape in Drawer & 6$\times$ & 0.2$\times$ & \\
ManiSkill3 LiftPegUpright & 1$\times$ & 1$\times$ & \\
LIBERO-Long (SmolVLA) & 8$\times$ & 4$\times$ & 1$\to$25 \\
RoboTwin 2.0, 5 tasks ($\pi_{0.5}$) & 4$\times$ & 1$\times$ & \\
\bottomrule
\end{tabular*}
\vskip -0.1in
\end{table}

\Cref{fig:changes} summarizes what the agents changed in each experiment. Beyond fixing the code, agents also changed how much data to collect and how to collect it. They found that more data usually helps, and collected more demonstrations than the official count in 7 of 13 experiments, up to ten times as many on \emph{ALOHA Insertion}, where success kept rising with each increase. They also varied how the data were collected. Noise-injected data appear in five of the thirteen final recipes, all of them tasks with precise insertion or placement steps, and several final datasets combine demonstrations collected under different perturbations, such as three noise scales on \emph{Three Piece Assembly} or clean and pushed demonstrations on \emph{LiftPegUpright} (\cref{tab:app-changes}).

Agents then adapted the training to the new data. They found that training longer usually helps, and trained longer in 6 of 13 experiments, up to five times (\cref{tab:recipes}). On \emph{MimicGen Kitchen}, the same data reached 54, 78 and 99 of 100 development scenes after 100k, 300k and 500k steps. Agents also chose checkpoints by evaluation rather than validation loss, which mattered on \emph{ALOHA Insertion}, and changed how many predicted actions the policy executes before replanning in four experiments.

\subsection{\emph{Checking} Each Change}
\label{sec:didnotwork}

Agents checked every change by collecting new data, retraining and re-evaluating on the same development scenes, and kept a change only if the policy improved. The kept changes are the filled marks in \cref{fig:changes} and make up the final recipes in \cref{tab:recipes}. As the hollow and slashed marks in \cref{fig:changes} show, not every change helped. (1) More noise is not always better. On \emph{MimicGen Coffee}, doubling the noise scale from 0.05 to 0.1 dropped development success from 97 to 46 of 100. (2) Longer training eventually stops helping. On \emph{LIBERO-Long} (SmolVLA), 200k training steps did no better than 100k, so further gains had to come from fixing the code. (3) Policies also imitate deliberate errors. On \emph{robomimic Square}, demonstrations that closed the gripper too high on purpose and then retried taught the policy to close too high, and development success fell from 98 to 60 of 100.

\section{Related Work}
\label{sec:related}

\paragraph{Imitation learning and demonstration quality.}
Imitation learning trains robot policies from demonstrations, from behavioral cloning~\cite{pomerleau1989alvinn} to diffusion, transformer and vision-language-action policies~\cite{chi2023diffusion,zhao2023act,brohan2023rt1,oxe2024,octo2024,kim2024openvla,black2025pi0,black2025pi05,shukor2025smolvla}. Prior work studies how demonstration sources and quality affect these policies~\cite{mandlekar2021matters,belkhale2023dataquality} and selects demonstrations using mutual information, influence or learned data values~\cite{hejna2025deminf,agia2025cupid,dass2025datamil,gandhi2022eliciting}. We keep the policy fixed and change the data generator and training recipe.

\paragraph{Observability, multimodality and covariate shift.}
Privileged information, hidden contexts and multimodal actions limit imitation~\cite{weihs2021advisor,warrington2021a2d,swamy2022unobserved,florence2021ibc,shafiullah2022bet}, and DAgger and DART cover recovery states~\cite{ross2011dagger,laskey2017dart}. We use these mechanisms to interpret what the agents find.

\paragraph{Synthetic data and code for robotics.}
Demonstration generators~\cite{mandlekar2023mimicgen,jiang2025dexmimicgen,garrett2024skillmimicgen,xue2025demogen,chen2025robotwin2,nasiriany2024robocasa} and language models that write robot code, rewards, tasks and data~\cite{liang2023cap,singh2023progprompt,huang2023voxposer,ma2024eureka,wang2024voyager,wang2024robogen,wang2024gensim,ha2023scalingup,ahn2024autort,khanal2026diseil} mainly aim for demonstrations or programs that succeed, and graph-as-policy programs and coding agents now solve manipulation tasks directly~\cite{chen2026gap,xie2026vabar,shen2026embodiedswe,chen2026controlled} or improve policy training algorithms on real robots~\cite{xiao2026enpire}. We instead keep the training algorithm fixed and use a coding agent to curate the demonstrations and adapt the training recipe, maximizing the success of the policy trained on them.

\paragraph{Machine teaching and agents for ML engineering.}
Machine teaching designs training data for a specified learner~\cite{zhu2015machineteaching,zhu2018overview}, and coding agents now run machine learning experiments~\cite{yang2024sweagent,huang2024mlagentbench,chan2025mlebench,jiang2025aide,lu2024aiscientist}. Our agent must also connect physical execution errors to edits of the privileged code.

\section{Discussion}
\label{sec:discussion}

\paragraph{Limitations and Future Work.}
First, we study tasks with a fixed scene distribution and do not address generalization to new objects, layouts or environments.
Second, most of our results are in simulation, and only two tasks were evaluated on a real robot.
Finally, our multi-task suites have at most ten tasks, and improving many more tasks at a time will likely require multi-agent systems.

Agentic Data Curation addresses the \emph{teacher--student performance gap} and trains student policies that reach near privileged-code success without a human in the loop. Since the whole process runs autonomously, it opens a path to high-quality training data and policies at a much larger scale, across many more tasks, robots and policies. We release all code, data and checkpoints, and welcome community contributions to generate higher-quality data across more benchmarks.

\bibliography{refs}
\bibliographystyle{icml2026}

\newpage
\appendix
\onecolumn
\section{Experiments and Default Recipes}
\label{app:budget}

\Cref{tab:app-settings} lists the thirteen experiments and the default recipe of each policy, which is the benchmark's official recipe. The agent starts from it and may change only the code, the data, the training length, the saved checkpoint and the actions executed per chunk.

\begin{table}[H]
\caption{\textbf{Experiments and Default Recipes.} Demos is the benchmark's number of demonstrations, which is also the size of the initial code data. Length, batch and actions per chunk are the defaults of the official recipe. The last column gives the source of the benchmark-data column of \cref{tab:main-single}. The initial code data and final code data columns are always collected and trained by us.}
\label{tab:app-settings}
\vskip 0.05in
\centering\footnotesize
\setlength{\tabcolsep}{3pt}
\resizebox{\textwidth}{!}{\begin{tabular}{@{}llrrrrrl@{}}
\toprule
Experiment & Policy (implementation, input) & Demos & \begin{tabular}[b]{@{}r@{}}Length\\(steps)\end{tabular} & Batch & \begin{tabular}[b]{@{}r@{}}Actions\\per chunk\end{tabular} & \begin{tabular}[b]{@{}r@{}}Held-out\\scenes\end{tabular} & \begin{tabular}[b]{@{}l@{}}Benchmark\\data\end{tabular} \\
\midrule
robomimic Square & BC-RNN (robomimic, state) & 200 & 200k & 100 & 1 & 200 & ours \\
MimicGen Three Piece Assembly & BC-Transformer (robomimic, state) & 1,000 & 200k & 100 & 1 & 200 & ours \\
RoboTwin 2.0 Pick Dual Bottles & Diffusion Policy (RoboTwin, image) & 50 & 600 epochs & 128 & 6 & 200 & ours \\
MimicGen Kitchen & Diffusion Policy (LeRobot, image) & 1,000 & 100k & 64 & 8 & 200 & ours \\
SimScale Put Pot on Cooktop & Diffusion Policy (LeRobot, image) & 100 & 100k & 64 & 8 & 200 & ours \\
ALOHA Insertion & ACT (official, image) & 50 & 2,000 epochs & 8 & 1 & 200 & ours \\
MimicGen Coffee & ACT (LeRobot, image) & 1,000 & 100k & 128 & 20 & 200 & ours \\
VABAR Scissor Hanging & ACT (LeRobot, image) & 200 & 100k & 128 & 20 & 200 & ours \\
RoboSimStudio Insert Plate & ACT (LeRobot, image) & 200 & 100k & 128 & 20 & 200 & none \\
RoboSimStudio Tape in Drawer & ACT (LeRobot, image) & 200 & 100k & 128 & 20 & 200 & none \\
ManiSkill3 LiftPegUpright & ACT (LeRobot, image) & 1,000 & 100k & 128 & 20 & 200 & ours \\
\midrule
LIBERO-Long, 10 tasks & SmolVLA (LeRobot, image+language) & 379 & 25k & 32 & 1 & 500 & ours \\
RoboTwin 2.0, 5 tasks & $\pi_{0.5}$ (openpi, image+language) & 250 & 40k & 64 & 50 & 250 & ours \\
\bottomrule
\end{tabular}}
\end{table}

\paragraph{What we took from the benchmarks.}
For every row with official demonstrations, we train the policy on them ourselves with the official recipe and evaluate it on the same held-out scenes as the other two columns. RoboSimStudio provides no demonstrations, so for its two real-world twins, \emph{Insert Plate} and \emph{Tape in Drawer}, we report the initial data as their benchmark data. For \emph{LIBERO-Long}, all three SmolVLA columns use our default recipe (25k steps from the pretrained SmolVLA checkpoint) on the \emph{LIBERO-Long} demonstrations only. For $\pi_{0.5}$ on \emph{RoboTwin 2.0}, all three columns use the same full fine-tune recipe (\texttt{pi05\_aloha\_full\_base}, batch 64), with 40k steps as the default length. The official data have 50 demonstrations per task.

\subsection{Budgets and Protocol}

Each initial privileged code program is written by a separate authoring agent on development scenes until it succeeds on at least 98\% of them, and is accepted when it also succeeds on at least 97\% of the 500 held-out scenes. Every improvement run stayed within its budget (\cref{tab:app-budgets}), and the reported policy is the one the agent submitted, without retraining.

\begin{table}[H]
\caption{\textbf{Budget of Every Improvement Run.} Trainings count official-length trainings, and the length cap is the longest single training as a multiple of the official one. Agent time is the agent's own working time, excluding time spent waiting for jobs.}
\label{tab:app-budgets}
\vskip 0.05in
\centering\small
\setlength{\tabcolsep}{6pt}
\begin{tabular}{@{}lrrrrr@{}}
\toprule
Experiments & Demonstrations & Training & Length cap & Submissions & Agent time \\
\midrule
Single-task (11 experiments) & 10,000 & 40 official-length trainings & 5$\times$ & 3 & 10 h \\
Multi-task VLA (2 suites) & 20,000 & 4M policy training steps & 8$\times$ & 5 & 10 h \\
\bottomrule
\end{tabular}
\end{table}

\section{The Improvement Loop in Detail}
\label{app:loop}

Each improvement run is one Claude Opus~5.5 session in its own workspace. The agent starts with a prompt, the initial code, the initial code data and the initial policy $\pi_0$, the node-aligned failure analysis of that policy on 100 development scenes, the five repair guides, and the tools of \cref{tab:tools}. The prompt gives the goal, what is fixed and what the agent may change, the task and the policy's inputs and outputs, short guidance, the budget and the tools. It is the same for every experiment apart from the task and simulator details. Every data collection, training, evaluation and evaluation submission is queued on the GPU machines and charged to a budget ledger.

\paragraph{Turns.}
The agent works in turns. A driver starts a new turn when one of its jobs finishes, when an automatic evaluation of a new checkpoint lands, or every two hours. The wake-up message starts with the budget line, which gives the demonstrations, training steps and submissions left and the working time used, followed by the status of every job. The agent ends each turn by writing \texttt{WAIT} or \texttt{DONE}, and keeps a log of what it tried, why and what it gave as its memory across turns. Only time inside turns counts as working time.

\paragraph{One iteration.}
Each iteration has four parts. (1) The agent picks a hypothesis from its development evaluations, the failure analysis, rollout videos or the repair guides. (2) It changes the code, the data or the training recipe, and saves every change to the code as a new version. (3) It checks the code on development scenes, collects data, trains the policy and evaluates its checkpoints on development scenes. (4) It compares the new policy with earlier ones on the same development scenes and keeps or drops the change. Agents often ran several iterations at once when the budget and the GPUs allowed.

\paragraph{Evaluation submission and stopping.}
When a policy looks ready, the agent submits it for held-out evaluation and receives only its success. The prompt sets a target of 98\%. Once a submission reaches it, the agent may try a few cheap ideas and then stops. Below the target, it keeps improving until the budget or its working time runs out. It may stop earlier only after trying its ideas across the toolset, and then states in its final report what it tried, what each gave and why it expects no further gain. The driver also ends the run when a submission is nearly perfect.

\paragraph{Multi-task suites.}
The prompt adds that each task counts equally, and asks the agent to track development success per task and to work on the weakest tasks one by one. At each new development result, the agent also received a short note with the result and a reminder of the goal. The reminder asked for near-perfect success on all tasks, to keep improving every task's code, weakest first, and to use the full toolset. It contained no findings from other improvement runs, and all choices stayed with the agent.

\section{What the Agents Changed, per Experiment}
\label{app:discoveries}

\Cref{tab:app-changes} summarizes each final code program, its data and its training.

\begin{table}[!ht]
\caption{\textbf{Final Code, Data and Training, per Experiment.} Main changes to the code, the final training set, and changes to the default recipe of \cref{tab:app-settings}.}
\label{tab:app-changes}
\vskip 0.05in
\centering\footnotesize
\setlength{\tabcolsep}{3pt}\renewcommand{\arraystretch}{1.0}
\begin{tabular}{@{}l>{\raggedright}p{2.55in}>{\raggedright}p{1.2in}>{\raggedright\arraybackslash}p{1.05in}@{}}
\toprule
Experiment & Code & Final data & Training \\
\midrule
robomimic Square & Scripted program that moves and turns the wrist in one motion; grasp against the table; centring funnel over the peg & 200 demos, noise 0.1 & 400k steps (2$\times$) \\
MimicGen Three Piece Assembly & Scripted program with one fixed sequence of steps, each ending on a visible condition, and a fixed top-down hand & 1,000 demos, noise 0.05/0.1/0.15 mix & 1M steps (5$\times$) \\
RoboTwin 2.0 Pick Dual Bottles & Gripper centre 1.4\,cm past the bottle axis instead of 1\,cm short & 100 demos, clean & default \\
MimicGen Kitchen & Switch push ends at the stop; pot released at once; one bread grasp & 982 demos, noise 0.05 & 500k steps (5$\times$) \\
SimScale Put Pot on Cooktop & Wire handle seated 5\,cm deep; hidden pauses removed; low carry to the cooktop & 100 demos, noise 0.01 & 12 actions per chunk (default 8) \\
ALOHA Insertion & Larger stand-off from the socket while carrying and aligning & 507 demos, clean & 600 epochs, last checkpoint \\
MimicGen Coffee & Scripted program without pauses; one wrist-angle rule; lid closed along an arc around the hinge & 992 demos, noise 0.05 & 50k-step checkpoint, 2 actions per chunk \\
VABAR Scissor Hanging & Blocked lowering step removed; shorter waits; offset-and-correct approach & 1,000 demos, clean & default \\
RoboSimStudio Insert Plate & Left wrist camera parked beside the rack for a side view of the insertion; fewer settle holds & 1,000 demos, clean & 50k-step checkpoint, 40 actions per chunk \\
RoboSimStudio Tape in Drawer & Drawer closed in one push instead of repeated retries; wider jaw; grasp close and release without settle waits & 1,200 demos, clean & 20k-step checkpoint \\
ManiSkill3 LiftPegUpright & Descent ends at the grasp pose; grip point farther in; peg re-measured at the hover & 1,000 demos, half with a peg push & 80k-step checkpoint \\
\midrule
LIBERO-Long (SmolVLA) & Gripper commanded only until the jaws stop (all tasks); deeper or radial grasps (2 tasks); one door-opening mode (1 task) & 3,099 demos, about 300 per task & 200k steps (8$\times$), 25 actions per chunk \\
RoboTwin 2.0, 5 tasks ($\pi_{0.5}$) & Deeper presses and one arm choice (Switch); set down before release (Can/pot); low, level carry (Bottles); only the Switch fix had a measurable effect & 950 demos, 100--280 per task, part with pushes & default (40k steps) \\
\bottomrule
\end{tabular}
\end{table}


\section{Resource Use}
\label{app:usage}

\Cref{tab:app-usage} reports what each single-task improvement run used. Most of each run was spent waiting for data collection and training, and the agent's own working time stayed under three hours.

\begin{table}[!htbp]
\caption{\textbf{Resource Use per Single-Task Improvement Run.} Code versions count saved versions of the privileged code, trainings count training jobs, and demos charged are the demonstrations collected against the budget. Agent time is the agent's own working time, excluding time spent waiting for jobs. Cost is the API cost at list prices.}
\label{tab:app-usage}
\vskip 0.05in
\centering\footnotesize
\setlength{\tabcolsep}{6pt}
\begin{tabular}{@{}lrrrrrr@{}}
\toprule
Experiment & \begin{tabular}[b]{@{}r@{}}Code\\versions\end{tabular} & Trainings & \begin{tabular}[b]{@{}r@{}}Demos\\charged\end{tabular} & \begin{tabular}[b]{@{}r@{}}Submis-\\sions\end{tabular} & \begin{tabular}[b]{@{}r@{}}Agent\\time (h)\end{tabular} & \begin{tabular}[b]{@{}r@{}}Cost\\(USD)\end{tabular} \\
\midrule
robomimic Square & 8 & 18 & 3,248 & 2 & 1.02 & 20.53 \\
MimicGen Three Piece Assembly & 10 & 27 & 8,852 & 3 & 1.92 & 56.86 \\
RoboTwin 2.0 Pick Dual Bottles & 6 & 15 & 1,100 & 1 & 1.17 & 28.40 \\
MimicGen Kitchen & 6 & 10 & 5,382 & 2 & 0.58 & 97.23 \\
SimScale Put Pot on Cooktop & 9 & 16 & 1,300 & 3 & 0.95 & 75.94 \\
ALOHA Insertion & 2 & 13 & 2,012 & 1 & 0.44 & 14.84 \\
MimicGen Coffee & 10 & 17 & 9,964 & 1 & 1.46 & 59.73 \\
VABAR Scissor Hanging & 3 & 5 & 1,000 & 1 & 0.76 & 20.87 \\
RoboSimStudio Insert Plate & 9 & 19 & 6,000 & 3 & 2.57 & 154.36 \\
RoboSimStudio Tape in Drawer & 21 & 28 & 4,200 & 3 & 2.62 & 124.81 \\
ManiSkill3 LiftPegUpright & 4 & 5 & 4,300 & 2 & 0.24 & 8.18 \\
\midrule
Total & 88 & 173 & 47,358 & 22 & 13.73 & 661.75 \\
\bottomrule
\end{tabular}
\end{table}

\end{document}